%% file: iclr2027_conference.tex
\documentclass{article} % For LaTeX2e
\usepackage{iclr2027_conference,times}

\input{math_commands.tex}

\usepackage{hyperref}
\usepackage{url}
\usepackage{xcolor}
\usepackage{graphicx}
\usepackage{booktabs}
\usepackage{multirow}
\usepackage{subcaption}
\newcommand{\se}[2]{#1\textsubscript{$\pm$#2}}
\usepackage{tcolorbox}
\usepackage{wrapfig}
\usepackage{placeins}
\usepackage{enumitem}
\usepackage{fontawesome5}
\newtcolorbox{promptbox}[1]{colback=gray!5, colframe=gray!60, boxrule=0.5pt, arc=1mm, left=1mm, right=1mm, top=0.5mm, bottom=0.5mm, title=#1, fonttitle=\small\bfseries, fontupper=\small\ttfamily}

\title{
The Materials Scientist Agent:
Reinforcement Learning for Crystal Discovery 
}

\author{Alfonso Amayuelas\textsuperscript{1}, Andy Xu\textsuperscript{2}, Shuyi Jia\textsuperscript{3},
Stephen D. Wilson\textsuperscript{1}, William Yang Wang\textsuperscript{1}\\
\textsuperscript{1}UC Santa Barbara, \textsuperscript{2}Independent Researcher, \textsuperscript{3}Georgia Institute of Technology \\
Correspondence: \texttt{amayuelas@ucsb.edu}
}

\iclrfinalcopy % camera-ready version
\begin{document}

\maketitle

\begin{abstract}
Discovering new inorganic crystals can be seen as a search problem, where the evaluation reveals if a candidate is stable, but not how to improve it. For this purpose, we develop an LLM-based agent and train a 4B model to do targeted materials search. We give the model computational tools, have it propose candidates in a Wyckoff representation, check their novelty, and evaluate their stability and properties over multiple turns. To stop the agent from resubmitting one good material, we score a group of attempts together and split credit between repeated structures. We evaluate on in-domain compositions from MP-20, out-of-domain from WBM, and band-gap targets, judging every structure with held-out MLIPs. Reinforcement learning nearly doubles the rate of stable, unique, and novel (S.U.N.) structures over supervised fine-tuning, on known and unknown compositions, and the resulting 4B agent outperforms GLM-5.3 Flash and nearly matches Gemini 3.1 Pro, the teacher model. For band-gap targets, it finds up to $7\times$ more S.U.N. wide-gap materials than a state-of-the-art language model for crystal generation. With Gemini 4 Argon as the teacher, the same model surpasses Gemini 3.1 Pro on composition-conditioned tasks. We also show how the agent can be used to search for lead-free perovskites for solar cells.
\end{abstract}

\section{Introduction}

% intro materials
The discovery of new materials with certain properties is central to advances in energy conversion \citep{green2014emergence, zhao2020designing}, electronics \citep{chhowalla2016two}, and structural engineering \citep{george2019high}. For inorganic crystals, this requires navigating a large space of chemical compositions and atomic arrangements to identify structures that are both stable and suited to a desired application. This search is inherently iterative, where scientists start from known materials, propose candidates, evaluate their properties, and refine their hypotheses.

% intro ai agents
AI agents use language models to select and execute actions, interacting with external tools and using their feedback to decide their next action \citep{yao2023react}. This loop makes them a great fit for scientific workflows that require iterative reasoning and evaluation. In the context of materials design, an agent can combine tools from information retrieval, crystal structure generation, or computational property prediction. 

% previous approaches
%Computational approaches have accelerated materials discovery through several directions. Graph neural networks predict crystal stability and guide candidate selection through active learning, as in GNoME \citep{merchant2023scaling}. Diffusion-based generative models, such as MatterGen \citep{zeni2025generative}, propose crystal structures conditioned on properties, while language-model approaches such as PLaID++ \citep{xu2025plaid++}  improve crystal generation at post-training. More recently, MatAgent \citep{takahara2025accelerated} combines structure generation and property prediction tools in an iterative, feedback-driven workflow.

Computational approaches have accelerated materials discovery in several directions. Graph neural networks predict crystal stability and guide candidate selection, as in GNoME \citep{merchant2023scaling}. Diffusion models such as MatterGen \citep{zeni2025generative} propose crystals conditioned on properties, while language models such as PLaID++ \citep{xu2025plaid++} improve generation through post-training. More recently, MatAgent \citep{takahara2025accelerated} combines generation and property prediction tools in an iterative, feedback-driven workflow.

% the problem/question
Building on these advances, effective materials discovery requires learning how to guide the model to search relevant areas of crystal space.
% Discovering inorganic crystals requires determining which elements to combine and how to arrange them into structures that are stable and, when specified, exhibit certain properties. 
While evaluating a candidate can indicate whether it is promising, it does not directly provide a signal on how to improve it or which structure to explore next. The underlying problem is therefore how to use feedback from individual evaluations to guide a search toward diverse, previously unknown materials. This raises our main questions: \emph{Can an AI agent learn to turn computational feedback into an effective strategy for crystal discovery? And can reinforcement learning teach the language model to recursively improve its discovery?}

% waht we do
% maybe we give a name to the framework
In this work, we develop an LLM-based agent framework to discover inorganic crystal structures, and train a Qwen3.5-4B model \citep{bai2023qwen} on it. The agent interacts with the environment through tools that allow it to retrieve known structures, propose candidates in a Wyckoff-based text representation, substitute elements, check novelty, evaluate stability and target properties, and submit a final structure. We evaluate this agent's capabilities across open-ended crystal discovery, composition-conditioned design, and property-conditioned band gap generation. The implemented reward combines structural validity, constraint satisfaction, stability, novelty, and diversity, encouraging the agent to discover promising materials rather than repeatedly generating the same candidate.

In our experiments, reinforcement learning nearly doubles the rate of stable, unique, and novel (S.U.N.) structures compared with SFT, mostly by learning to use more search budget. This gain holds for compositions from WBM that the agent never saw during training, and brings our 4B model close to Gemini 3.1 Pro, its teacher model. With SFT data from the stronger Gemini 4 Argon, the same model reaches about 25\% and surpasses Gemini 3.1 Pro at the metastable threshold. We judge all structures with held-out MLIPs, and validate a subset of the model's discoveries with DFT, where 23 out of 24 lie close to the hull. For band-gap targets, the agent finds several times more S.U.N. materials than PLaID++ \citep{xu2025plaid++}. Finally, we demonstrate the agent's usefulness in real world materials' design, where our agent searches for lead-free perovskites for solar cells.

\begin{figure}[t]
    \vspace{-20pt}
    \centering
    \begin{subfigure}[b]{0.95\linewidth}
        \centering
        \includegraphics[width=\linewidth]{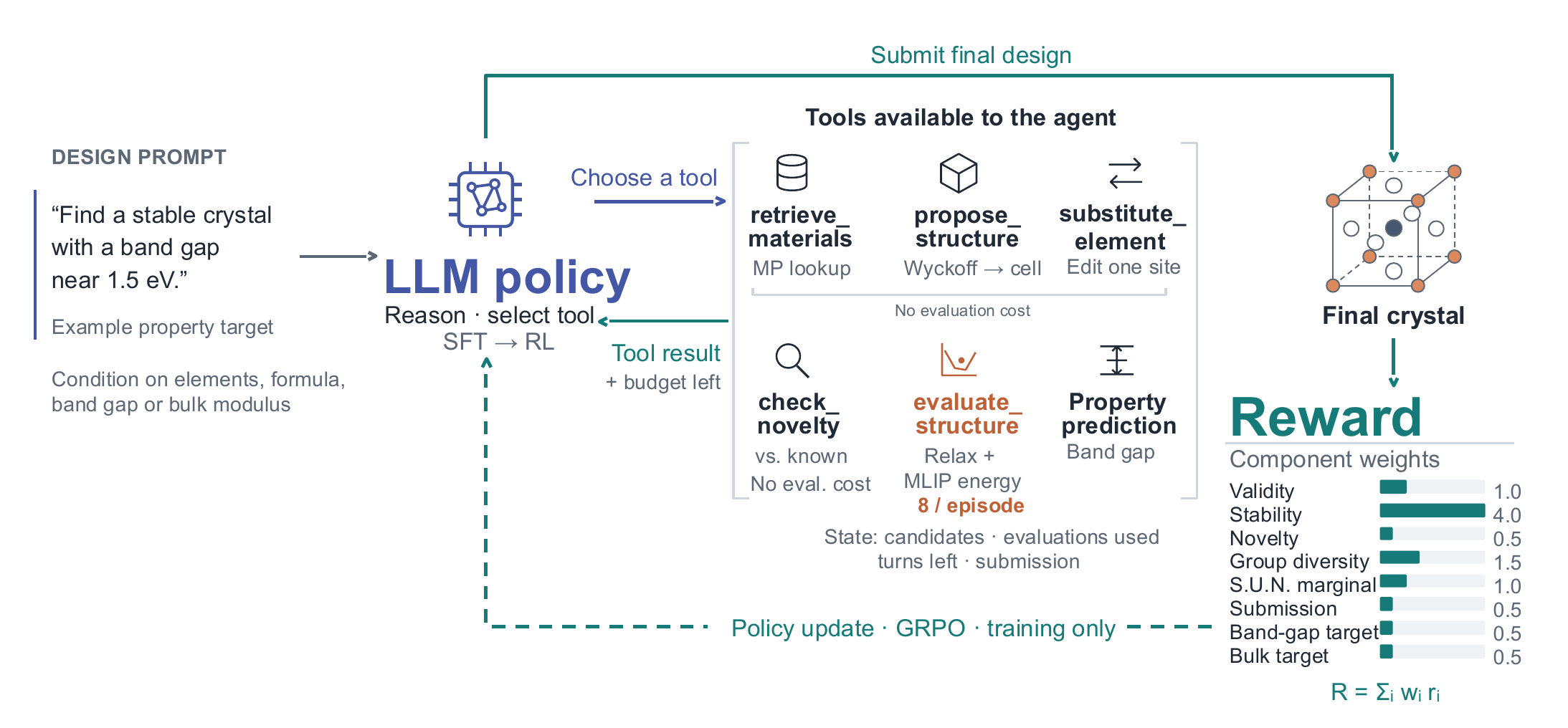}
        \caption{Training of the agent over multiple turns and tools until it submits a crystal, scored by the reward.}
        \label{fig:framework-agent}
    \end{subfigure}
    \hfill
    \begin{subfigure}[b]{0.95\linewidth}
        \centering
        \includegraphics[width=\linewidth]{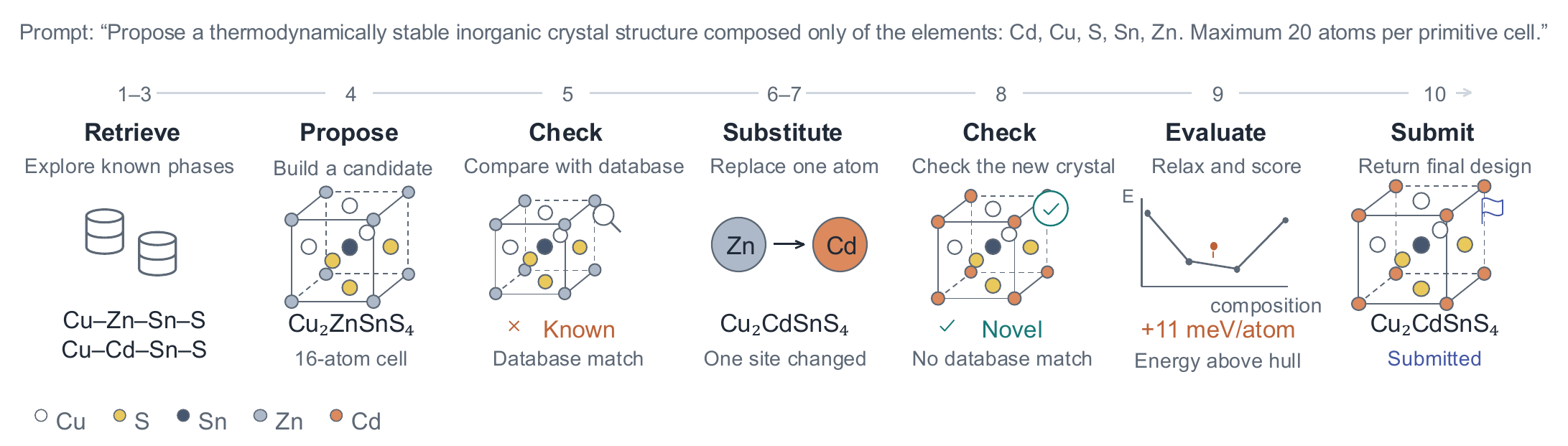}
        \caption{Sample episode of multiple turns in the agent.}
        \label{fig:framework-example}
    \end{subfigure}
    \caption{Framework of the LLM-based agent to discover crystals with computational tools.}
    \label{fig:framework}
    \vspace{-10pt}
\end{figure}

\begin{itemize}[leftmargin=*]
    \item \textbf{An LLM-based agent for crystal discovery.} We build an environment where an agent can look up known materials, propose new structures as text, check whether they are novel, and estimate their stability and properties before submission.
    \item \textbf{A small agent that competes with larger models.} We train Qwen3.5-4B with fine-tuning and then reinforcement learning, with a reward that scores attempts together so that repeating a material is penalized. It nearly matches Gemini 3.1 Pro, its teacher, on composition-conditioned discovery, and surpasses it when trained on data from a stronger teacher, Gemini 4 Argon. DFT confirms almost all the discoveries we check.
    \item \textbf{Conditioned materials discovery.} For band-gap targets, the agent finds up to seven times more stable, unique, and novel wide-gap materials than the previous best language model, and we use it to search for lead-free perovskites for solar cells.
\end{itemize}

\section{Related Work}

\paragraph{Generative Models for Crystal Structures}
Previous works, like CDVAE \citep{xie2022crystal}, used variational autoencoders to generate crystals by learning the distribution of known stable materials and sampling from it, later replaced by diffusion and flow matching \citep{jiao2023crystal, miller2024flowmm}. MatterGen \citep{zeni2025generative} added conditioning on a target property. In all of them a structure is produced in one pass, so what a stability calculation says about it cannot change how the next one is generated.

\paragraph{Language Models for Crystal Generation}
With the growing capabilities of language models, they can now write the structure as text. To take advantage of this, practitioners fine-tune them to produce it either as a CIF file \citep{antunes2024crystal, gruver2024fine} or through Wyckoff representations, which encode the symmetry of the crystal and make the output shorter \citep{zhu2024wycryst, kazeev2025wyckoff}. PLaID++ \citep{xu2025plaid++} is closer to our work as it post-trains a model on preference pairs ranked by an interatomic potential, so the model does learn from computational feedback. The feedback is collected in advance and at inference time the model writes a single structure. MatExpert \citep{ding2025matexpert} fine-tunes LLMs for a retrieve, modify and generate pipeline that mimics human experts, but also runs it in a single pass, with no evaluation feedback and no reinforcement learning.

\paragraph{LLM Agents for Science}
LLM Agents use tools and reason on their feedback \citep{yao2023react}. There is a great interest to connect them to scientific tools so they can run autonomous scientific workflows. ChemCrow \citep{m2024augmenting} and Coscientist \citep{boiko2023autonomous} plan and run chemistry experiments, LLaMP answers materials questions by querying the Materials Project \citep{chiang-etal-2025-llamp}, and MatAgent alternates between generating a structure and predicting its properties \citep{takahara2025accelerated}. MatLLMSearch \citep{gan2025matllmsearch} and LLEMA \citep{abhyankar2026llema} place off-the-shelf LLMs in an evolutionary loop, guided by stability feedback from an interatomic potential or by surrogate property models with memories of past successes and failures in the prompt, and SparksMatter \citep{ghafarollahi2025autonomous} uses GPT-4-family agents to orchestrate pretrained tools, leaving reinforcement learning to future work. These works show how tool feedback helps. However, they all prompt fixed models that lose the information learned after every run, so the search strategy lives in the prompt or in an external loop rather than in the model's weights.

\paragraph{Reinforcement Learning for Molecular Design and Tool Use}
Reinforcement learning has been proven effective in molecular design for some use cases. \citet{olivecrona2017molecular} optimizes a policy against a computed score  and GFlowNets \citep{bengio2021flow} were introduced to find many different good candidates rather than a single best one, which is what our reward also aims for. Separately, reinforcement learning with verifiable rewards is now standard for post-training language models \citep{shao2024deepseekmath, guo2025deepseek}, including multi-turn settings where the model calls tools and is rewarded at the end \citep{jin2025search}. In our work, we bring the two together and train a language model to search for crystals with tools.

\section{Background}
\label{sec:background}

\paragraph{Crystallography}
A crystal consists of atoms arranged in a repeating three-dimensional pattern. Its unit cell is described by three lengths $(l_1,l_2,l_3)$, three angles $(\theta_1,\theta_2,\theta_3)$, and the elements and positions of its atoms. Each atom has an element $e_i$ and fractional coordinates $(x_i,y_i,z_i)$ relative to the cell. Symmetry makes this description more compact. A crystal's space group specifies operations that relate different atomic sites, while Wyckoff positions allow these sites to be described through representatives \citep{hahn1983international}. Applying the symmetry operations recovers the remaining atoms. This provides a compact text representation for language models, as used in PLaID++ \citep{xu2025plaid++}.

A proposed structure must be evaluated to determine whether it is energetically favorable. First, its atomic positions and cell are adjusted to a local energy minimum, a process called relaxation. Its energy can then be compared with competing materials of the same overall composition. The energy above the convex hull, $E_{\mathrm{hull}}$, measures the difference per atom from the lowest-energy combination of reference materials. A positive value means that decomposition could lower the energy, although some such structures can persist in a metastable state \citep{sun2016thermodynamic}. Density functional theory (DFT) provides the energies, forces, and stresses needed for these calculations, but is expensive for large numbers of candidates. Machine-learned interatomic potentials (MLIPs) approximate these quantities using models trained on DFT data, making repeated evaluations practical \citep{yang2024mattersim, fu2025learning, rhodes2025orb}.

\paragraph{Reinforcement Learning in LLMs}
Reinforcement learning (RL) trains a language model to generate responses that receive higher rewards. Given a prompt $x$, the model, or policy $\pi_\theta$, generates a response $y$, and a reward function scores it. Unlike supervised fine-tuning (SFT), which teaches the model to imitate demonstrations, RL updates the model toward responses with higher scores. Group Relative Policy Optimization (GRPO) \citep{shao2024deepseekmath} samples $G$ responses to the same prompt from the previous policy $\pi_{\mathrm{old}}$ and compares each reward $R_i$ with the rest of the group through the normalized advantage $\hat A_i=(R_i-\bar R)/\sigma_R$, where $\bar R$ and $\sigma_R$ are the group's mean and standard deviation, so that responses better than average get a positive advantage. Its objective is

\begin{equation}
\begin{split}
\mathcal{J}_{\mathrm{GRPO}}(\theta)
= \mathbb{E}\Bigg[\frac{1}{G}\sum_{i=1}^{G}\frac{1}{L_i}\sum_{t=1}^{L_i}
\Big[&\min\!\left(\rho_{i,t}\hat A_i,
\operatorname{clip}(\rho_{i,t},1-\epsilon,1+\epsilon)\hat A_i\right) \\
&-\beta D_{\mathrm{KL}}(\pi_\theta\|\pi_{\mathrm{ref}})_{i,t}\Big]\Bigg],
\end{split}
\label{eq:grpo-background}
\end{equation}

where the expectation is over prompts and sampled responses, $L_i$ is the length of response $i$, and
$\rho_{i,t}=\pi_\theta(y_{i,t}\mid x,y_{i,<t})/\pi_{\mathrm{old}}(y_{i,t}\mid x,y_{i,<t})$
is the ratio of the current and previous policies' probabilities for token $y_{i,t}$. Maximizing this objective encourages tokens from higher-reward responses and discourages those from lower-reward responses. Clipping with $\epsilon$ limits the incentive for large probability changes. The Kullback--Leibler (KL) penalty, weighted by $\beta$, discourages the policy from moving too far from a reference model $\pi_{\mathrm{ref}}$.

\section{Method}
\label{sec:method}

We train a language model to search for new crystal structures using computational tools (Figure~\ref{fig:framework}). The agent can propose a candidate, evaluate it, and use the result to decide what to try next. Training starts with examples of this process, followed by reinforcement learning that rewards the quality and diversity of the structures found.

\subsection{Problem Formulation}
\label{sec:problem}

A task is a prompt $x$ asking for a stable inorganic crystal. The prompt may add a constraint $c$: a set of elements or a chemical formula (composition-conditioned tasks), or a band-gap range (property-conditioned tasks). In unconditional tasks, the agent chooses both the composition and the structure. Appendix~\ref{app:prompts} shows example prompts.

The agent $\pi_\theta$ solves a task in an \emph{episode} of at most $T$ turns. At each turn, it writes its reasoning and calls tools, and the tool results are added to the conversation. The episode ends when the agent submits a structure $s$. We count $s$ as a \emph{discovery} if it is (i)~stable, $E_{\mathrm{hull}}(s) \le \delta$; (ii)~novel, meaning it matches no known structure; and (iii)~consistent with $c$. Finding the same material twice counts as one discovery, so the goal is for repeated episodes on the same prompt to find as many \emph{different} discoveries as possible.

\subsection{Agent and Environment}
\label{sec:environment}

The agent decides which tools to call and in what order. A typical episode retrieves known materials related to the request, proposes a candidate, checks that it is new, evaluates its stability, and then revises the candidate or submits it. Candidates are stored under identifiers, so the agent can return to any of them later. Appendix~\ref{app:trajectory} shows a complete episode. The tools support the following actions:
\begin{itemize}
    \item \textbf{Retrieve:} look up Materials Project entries for a formula or set of elements, including their stability and available properties.
    \item \textbf{Propose and modify:} create a candidate in the Wyckoff representation described in Section~\ref{sec:background}, or replace an element at an atomic site in an existing candidate. Both actions check charge balance.
    \item \textbf{Check novelty:} compare a candidate with Materials Project entries of that composition.
    \item \textbf{Evaluate:} relax a candidate with the reward MLIP, EquFlashV2, and return its formation energy and energy above the hull. A separate tool predicts its band gap.
    \item \textbf{Submit:} select one candidate as the final answer and end the episode.
\end{itemize}

Only charge-balanced candidates can be evaluated or submitted. Since relaxation and property calculations are expensive, each episode has a limit on the number of turns $T$ and on successful calls to each of these tools. The stability tool uses the same potential and relaxation settings as the reward calculation, so its feedback directly informs the agent about the quantity being optimized.

\subsection{Reward Design}
\label{sec:reward}

The goal is to reward the agent when finding structures that  are stable, novel, and satisfy the request. However, scoring each candidate independently can reward an agent for submitting the same material across many episodes. Our reward therefore considers both the quality of a candidate and whether it adds a different structure to the discoveries made across episodes.

\paragraph{Candidate quality.}
At the end of each episode, we score the final candidate with four terms. The validity term $r_{\mathrm{val}}$ is 1 if the structure parses, is charge-balanced, and matches its space group, and 0 otherwise. The novelty term $r_{\mathrm{nov}}$ is one minus the structural similarity to the closest Materials Project entry \citep{jain2013commentary}. The stability term $r_{\mathrm{stab}}$ relaxes the candidate and decreases smoothly from 1 on the hull as $E_{\mathrm{hull}}$ grows, so the agent receives a signal before it finds stable structures. It is close to 0 for candidates that match a known structure or do not use exactly the requested elements or formula. For property-conditioned tasks, the property term $r_{\mathrm{prop}}$ is 1 when the predicted band gap meets the target and decreases with the distance to it.

\paragraph{Credit for distinct discoveries.}
We sample a group of $G$ episodes for each prompt and compare their final structures with pymatgen's StructureMatcher \citep{ong2013pymatgen}. A candidate qualifies if it is novel, satisfies the request, and has $E_{\mathrm{hull}} \le 0.1$~eV/atom. When several episodes find the same qualifying structure, they share the credit for that discovery. For a qualifying candidate $i$, the discovery term is
\begin{equation}
r_{\mathrm{disc}} = \frac{1}{k_i},
\label{eq:discovery-credit}
\end{equation}
where $k_i$ is the number of matching structures in its group; candidates that do not qualify receive zero. For example, four occurrences of one structure receive $1/4$ each, while four different structures receive one each. Summed over the group, $r_{\mathrm{disc}}$ counts distinct qualifying structures.

\paragraph{Encouraging further exploration.}
The diversity term $r_{\mathrm{div}}$ is a fixed bonus for candidates with no structural match in their group, even before they are stable, which encourages exploration while stable discoveries remain rare. We also penalize repeats. Each candidate is identified by its formula and space group, and we keep a history of the last $H$ submissions scored during training. If the identifier is shared with another candidate in the group or appears in the history, $r_{\mathrm{stab}}$ is multiplied by 0.05; if it appears in the history, $r_{\mathrm{disc}}$ is set to 0. If Materials Project already has a stable structure with the same composition, both $r_{\mathrm{stab}}$ and $r_{\mathrm{disc}}$ are multiplied by 0.3.

Finally, a submission term $r_{\mathrm{sub}}$ encourages an explicit final answer. The reward for episode $i$ is the weighted sum of these terms, $R_i = \sum_j \lambda_j r_j$, with the weights $\lambda_j$ and exact terms in Appendix~\ref{app:reward}.

\subsection{Training Procedure}
\label{sec:training}

\paragraph{Supervised fine-tuning.}
We first collect episodes from a teacher model, Gemini 3.1 Pro for our main agent, using the same tools and environment, on training prompts disjoint from the evaluation prompts. We keep only episodes in which the teacher explicitly submits a valid and novel structure and evaluates its stability. For property-conditioned prompts, the structure must also reach the requested target. Of 2,000 episodes, 1,183 pass these filters, and we cap the most frequent task so that the final set of 1,123 episodes covers the task types more evenly. The same procedure with Gemini 4 Argon gives 1,312 episodes (Appendix~\ref{app:sft-data}). The agent is trained to reproduce the teacher's reasoning and tool calls using the next-token prediction loss, with the teacher's reasoning placed in the agent's own thinking block. Tool responses provide context but are excluded from the loss. This stage teaches the agent how to use the tools and carry a search through to a final submission.

\paragraph{Reinforcement learning.}
Starting from the fine-tuned model, we sample $G$ episodes for each prompt and score them using the reward in Section~\ref{sec:reward}. Following GRPO~\citep{shao2024deepseekmath}, the advantage of episode $i$ is its reward minus the group mean, $A_i = R_i - \frac{1}{G}\sum_{j=1}^{G} R_j$, without the division by the group standard deviation, as in Dr.~GRPO. Groups with equal rewards have zero advantage and are skipped. The advantage is assigned to the tokens generated by the agent in that episode; tool responses are excluded from the loss. We use the default loss of \texttt{prime-rl}, which differs from Equation~\ref{eq:grpo-background} in two ways. Following DPPO, it drops a token when its probability has already moved by more than 0.2 from the policy that generated the episode, in the direction of the advantage, instead of clipping the ratio, and it keeps the model close to the policy that generated the episodes, with a small penalty of weight $10^{-3}$, rather than to a reference model.

\section{Experimental Setting}
\label{sec:setting}

\paragraph{Training.} We train Qwen3.5-4B \citep{bai2023qwen} with \texttt{prime-rl} by Prime Intellect \citep{primeintellect2025prime-rl}. We train two agents that differ mainly in their SFT teacher. Our main agent uses about 1,100 episodes from Gemini 3.1 Pro. The second uses about 1,300 episodes from Gemini 4 Argon, a stronger teacher, with a longer context, more RL steps, and small changes to the reward (Appendix~\ref{app:training}). Unless stated otherwise, SFT and SFT+RL refer to the main agent. RL prompts are 50\% element-set, 20\% formula, 10\% unconditional, and 20\% property-conditioned tasks, with $G=16$ episodes per prompt and a history of $H=4{,}096$ submissions. Each episode allows at most $T=10$ turns, 8 stability evaluations, and 8 band-gap predictions.

\paragraph{Tasks.} We evaluate on four tasks with 8 episodes per prompt, sampled at temperature 1.0: 100 prompts (800 episodes) for in-domain and out-of-domain, 125 prompts (1,000 episodes) for band-gap, and 10,000 structures for unconditional, as in PLaID++. Composition-conditioned tasks are either \emph{in-domain}, with compositions from the MP-20 validation split \citep{xie2022crystal}, or \emph{out-of-domain}, with unseen compositions from WBM \citep{wang2021predicting}. The band-gap task uses the targets from PLaID++ \citep{xu2025plaid++}, which ask for a wide ($\ge 3$~eV), moderate (1--3~eV), or low (0.1--1~eV) gap.

\paragraph{Evaluation.} We relax each submitted structure for up to 500 steps with two MLIPs, Orb-v3 \citep{rhodes2025orb} and eSEN \citep{fu2025learning}, and compute $E_{\mathrm{hull}}$ against the Materials Project hull \citep{jain2013commentary}. Neither is used to train our main agent. The reward of the Argon-trained agent includes Orb-v3, so only eSEN is held out for it. We report the S.U.N. rate \citep{zeni2025generative}, the fraction of submissions that are stable, unique, and novel, counting matching structures once. A structure is stable only if both MLIPs agree, and we report two thresholds: $E_{\mathrm{hull}} \le 0$, as in PLaID++, and $E_{\mathrm{hull}} < 0.1$~eV/atom, the metastable threshold used by the reward. Novelty is checked against all of Materials Project, except in the unconditional task, which follows the protocol of PLaID++ with eSEN alone and novelty against the MP-20. For the band-gap task, we predict band gaps with the same model as the agent's tool, a band-gap head on MatterSim \citep{yang2024mattersim}, and with MEGNet \citep{chen2019graph}, which the agent never sees.

\paragraph{Baselines.} On the composition-conditioned tasks, we compare the base, SFT, and SFT+RL versions of the same model, which isolates what each training stage contributes, together with three frontier models, Gemini 3.1 Pro, Gemini 4 Argon, and GLM-5.3 Flash, prompted with the same tools and the same turn budget. The two Gemini models are also the SFT teachers, so they indicate what each agent imitates before RL. The remaining comparison depends on the task. PLaID++ \citep{xu2025plaid++} writes a structure in a single pass from a prompt that fixes a space group or a property target, so it applies to the unconditional and band-gap tasks but not to the composition-conditioned ones. For these two tasks we compare against its published numbers.

\section{Results}

\subsection{Composition-Conditioned Generation: In-Domain and Out-of-Domain}

\begin{figure}[h]
\centering
\begin{subfigure}[b]{0.49\linewidth}
    \centering
    \includegraphics{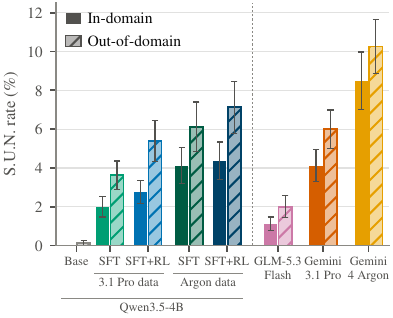}
    \caption{S.U.N. at $E_{\mathrm{hull}} \le 0$}
    \label{fig:id-ood-stable}
\end{subfigure}
\hfill
\begin{subfigure}[b]{0.49\linewidth}
    \centering
    \includegraphics{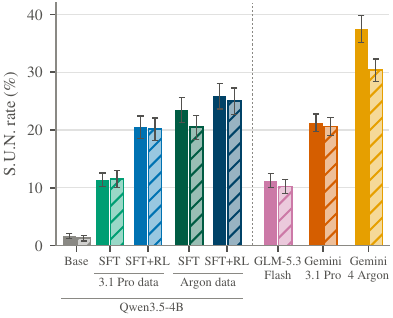}
    \caption{S.U.N. at $E_{\mathrm{hull}} < 0.1$}
    \label{fig:id-ood-metastable}
\end{subfigure}
\caption{S.U.N. rates on composition-conditioned tasks, with in-domain compositions from MP-20 and out-of-domain compositions from WBM, under the held-out consensus. Solid bars are in-domain and hatched bars out-of-domain, and error bars are bootstrap standard errors over prompts. SFT and SFT+RL are shown for each source of SFT data, Gemini 3.1 Pro and Gemini 4 Argon (darker bars). Exact values, with submission rates, are in Table~\ref{tab:id-ood}.}
\label{fig:id-ood}
\vspace{-10pt}
\end{figure}

We start with composition-conditioned tasks, where the prompt gives the elements or the formula and the agent has to find a stable, novel structure for it. Figure~\ref{fig:id-ood} compares the base, SFT, and SFT+RL versions of Qwen3.5-4B with three frontier models that use the same tools, and Table~\ref{tab:id-ood} in the appendix gives the exact numbers.

The base model rarely submits a structure, and after SFT on Gemini 3.1 Pro data the agent submits almost always but finds few discoveries. RL nearly doubles the S.U.N. rate at the metastable threshold, from about 11\% to 20\%, both in-domain and on the WBM compositions it never saw during training, with smaller gains at $E_{\mathrm{hull}} \le 0$. Much of this gain comes from a larger search budget, which we examine in Figure~\ref{fig:discussion-budget}. The reward MLIP gives rates close to the held-out consensus (Appendix~\ref{app:id-ood}), so the agent is not simply exploiting the model it was trained on. The 4B agent ends up close to Gemini 3.1 Pro, the model it learned from during SFT. The two are level at the metastable threshold, Gemini is still ahead at $E_{\mathrm{hull}} \le 0$, and both do better than GLM-5.3 Flash. The newer Gemini 4 Argon is ahead of every other model, both in-domain and out-of-domain.

We also train the same model on SFT episodes from Gemini 4 Argon instead of Gemini 3.1 Pro. The better teacher already helps at the SFT stage, where the agent is as good as our SFT+RL agent trained on Gemini 3.1 Pro data. RL raises the metastable rate from 20.5\% to 25.0\% out-of-domain, with a smaller change in-domain (23.5\% to 25.9\%) that is close to the standard error. This agent is above Gemini 3.1 Pro at the metastable threshold, also under eSEN alone, the only MLIP held out for it (29.5\% and 27.9\% against 23.5\% and 22.9\%, Table~\ref{tab:id-ood-judges}), but still behind its own teacher.

\subsection{Unconditional Generation}

In unconditional tasks the prompt does not fix the composition, so the agent has to choose both the elements and the structure. We follow the evaluation from \citet{xu2025plaid++}. We relax the structures with eSEN, compute stability against the same Materials Project hull with $E_{\mathrm{hull}} \le 0$, check novelty against the MP-20 training set, and count each group of matching structures once. Table~\ref{tab:uncond} compares 10,000 structures from each of our two RL agents with the numbers they report.

\begin{table}[h]
\centering
\caption{Unconditional generation over 10,000 samples, as a percentage of all samples, where our model leads on stability.}
\label{tab:uncond}
\small
\begin{tabular}{@{}lcccc@{}}
\toprule
& \multicolumn{2}{c}{Validity (\%)} & & \\
\cmidrule(lr){2-3}
Method & Structural & Composition & Stable (\%) & S.U.N. (\%) \\
\midrule
CDVAE \citep{xie2022crystal} & \textbf{100.0} & 86.7 & 1.6 & -- \\
DiffCSP \citep{jiao2023crystal} & \textbf{100.0} & 83.3 & 5.0 & 3.3 \\
FlowMM \citep{miller2024flowmm} & 96.9 & 83.2 & 4.6 & 2.8 \\
FlowLLM \citep{sriram2024flowllm} & 99.9 & 90.8 & 13.9 & 4.7 \\
MatterGen-MP \citep{zeni2025generative} & -- & -- & 13.0 & -- \\
CrystaLLM-70B \citep{antunes2024crystal} & 99.6 & 95.4 & 5.3 & -- \\
ADiT \citep{joshi2025all} & 99.7 & 92.1 & 15.4 & 5.3 \\
PLaID++, SFT only \citep{xu2025plaid++} & 99.8 & 91.2 & 7.2 & 3.6 \\
PLaID++, DPO \citep{xu2025plaid++} & 98.8 & 92.6 & 15.6 & 6.3 \\
PLaID++ \citep{xu2025plaid++} & 99.8 & 97.3 & 22.3 & \textbf{7.7} \\
\midrule
Qwen3.5-4B SFT+RL, Gemini 3.1 Pro data (ours) & 99.8 & 91.1 & 32.4 & 3.0 \\
Qwen3.5-4B SFT+RL, Gemini 4 Argon data (ours) & 99.8 & \textbf{98.0} & \textbf{45.9} & 5.5 \\
\bottomrule
\end{tabular}
\end{table}

Nearly all of our main agent's structures are structurally valid, and it has a higher stability rate than every baseline in the table, 32.4\% under eSEN, but its S.U.N. rate of 3.0\% is below PLaID++ (7.7\%) and its DPO variant (6.3\%), while close to DiffCSP and FlowMM. What holds it back is uniqueness. Its 3,237 stable structures reduce to only 318 distinct ones, because the agent keeps coming back to the same structures when nothing in the prompt pushes it elsewhere. The agent trained on Gemini 4 Argon data is more stable (45.9\%) and repeats itself less, with 560 distinct structures among its 4,587 stable ones. Its S.U.N. rate rises to 5.5\%, still below PLaID++. We leave open-ended diversity without specific constraints to future work.

\subsection{Property-conditioned: Band-gap}

The band gap decides whether a material behaves as a metal, a semiconductor, or an insulator, and asking for a range of band gaps is how one looks for materials for uses such as solar cells or high-voltage electronics. We evaluate our main agent on this task, which is harder than a composition constraint. The band gap cannot be read off a structure, so the agent has to pick the elements, estimate the gap with a tool, and try again when the estimate is off. Following PLaID++ \citep{xu2025plaid++}, which we use as a baseline, Table~\ref{tab:bandgap} counts the submissions that are S.U.N. and have a band gap above each threshold. The agent finds more such materials than PLaID++ at every threshold, and the difference grows with the threshold, from more than twice as many above 1~eV to more than seven times as many above 3~eV. The counts are about the same with MEGNet. Part of the difference comes from the search, as our agent can check the band gap up to 8 times per episode while PLaID++ writes each structure in one pass. Under MEGNet, 33.6\% of the submissions fall in the requested range, against about 13\% of MP-20 structures. The moderate range is the hardest (13.9\%), and in the low range most structures are in range for the agent's tool but not for MEGNet.

\begin{table}[h]
\centering
\caption{Band-gap discoveries per 1,000 submissions, counting the structures that are S.U.N. at $E_{\mathrm{hull}} \le 0$ and have a band gap above each threshold, $\pm$ bootstrap standard error over prompts.}
\label{tab:bandgap}
\small
\begin{tabular}{@{}llccc@{}}
\toprule
Model & Band gap & $>1$~eV & $>2$~eV & $>3$~eV \\
\midrule
PLaID++, no preference tuning & MEGNet & 4.0 & 1.0 & 0.0 \\
PLaID++, one iteration & MEGNet & 15.0 & 9.0 & 3.0 \\
\midrule
\multirow{2}{*}{Qwen3.5-4B SFT+RL (ours)} & MatterSim & \se{36.0}{6.3} & \se{29.0}{5.7} & \se{23.0}{5.2} \\
 & MEGNet & \se{35.0}{6.1} & \se{30.0}{5.8} & \se{25.0}{5.3} \\
\bottomrule
\end{tabular}
\end{table}

\subsection{Application: Lead-free perovskites}

As an application, we showcase how our main agent can search for lead-free perovskites. Halide perovskites such as CsPbI$_3$ are promising materials for solar cells and LEDs, and their band gap can be tuned by changing the elements they are made of. The best-performing ones contain lead, which is toxic, and finding lead-free alternatives with a similar band gap is still an open problem.

We prompt the agent for a stable and novel perovskite (formula ABX$_3$) that contains no lead and has a band gap within 0.2~eV of CsPbI$_3$, CsPbBr$_3$, or CsPbCl$_3$, and run 512 episodes for each of the three targets. 

\begin{wrapfigure}{r}{0.42\linewidth}
\centering
\vspace{-14pt}
\includegraphics[width=\linewidth]{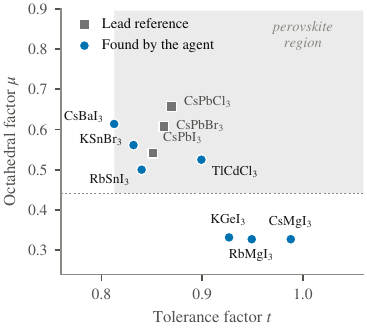}
\caption{Tolerance factor $t$ and octahedral factor $\mu$ of the lead compounds and of the lead-free materials found by the agent. The shaded area is where halide perovskites usually form.}
\label{fig:perovskite}
\vspace{-35pt}
\end{wrapfigure}

Almost all submitted structures (98.6\%) are lead-free, and 24 episodes (1.6\%) satisfy every condition, which gives 7 different materials, one of which, CsMgI$_3$, matches two targets (Table~\ref{tab:perovskite} in the appendix). All the matches for CsPbI$_3$ replace lead with tin or germanium, the elements researchers have studied most as lead substitutes. To see whether these compositions can actually form perovskites, we use the usual check based on the tolerance and octahedral factors, which compare the sizes of the ions. Three of the seven compositions, including both tin compounds, fall in the region where halide perovskites form, next to the lead compounds, and CsBaI$_3$ sits on its edge (Figure~\ref{fig:perovskite}). The other three, KGeI$_3$ and the two magnesium iodides, have a B cation too small for the octahedron of iodide atoms and are unlikely to be perovskites. Self-consistent DFT places the two new compositions, KGeI$_3$ and RbMgI$_3$, within 0.1~eV/atom of the hull. More details, the structures, and an example episode are in Appendix~\ref{app:perovskite}.

\section{Analysis and Ablations}

All the analyses in this section use our main agent, except the plain RL ablation, which uses Gemini 4 Argon data.

\begin{figure}[t]
    \centering
    \begin{minipage}[t]{0.3\linewidth}
        \centering
        \includegraphics[width=\linewidth]{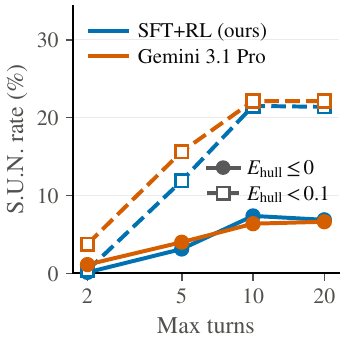}
        \captionof{figure}{S.U.N. rate against the turn limit.}
        \label{fig:discussion-turns}
    \end{minipage}
    \hfill
    \begin{minipage}[t]{0.3\linewidth}
        \centering
        \includegraphics[width=\linewidth]{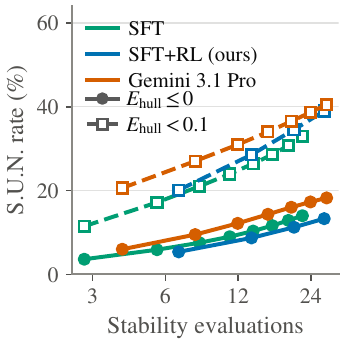}
        \captionof{figure}{S.U.N. rate of the best of $k$ episodes.}
        \label{fig:discussion-budget}
    \end{minipage}
    \hfill
    \begin{minipage}[t]{0.3\linewidth}
        \centering
        \includegraphics[width=\linewidth]{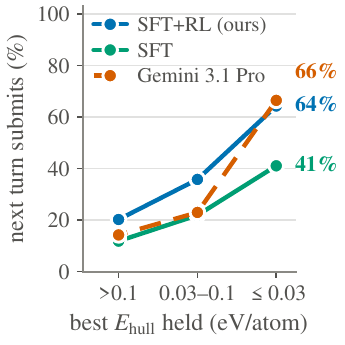}
        \captionof{figure}{Submission rate against the best $E_{\mathrm{hull}}$ found.}
        \label{fig:discussion-feedback}
    \end{minipage}
    \vspace{-10pt}
\end{figure}

\paragraph{Turn limit.} We evaluate the agent with Qwen-3.5 4B-SFT+RL and Gemini 3.1 Pro on the out-of-domain task with limits of 2, 5, 10, and 20 turns, judging the structures with the reward MLIP (Figure~\ref{fig:discussion-turns}). The agent's S.U.N. rate is close to zero with 2 turns, as it uses one of them to submit, and grows up to 10 turns, where both models reach their maximum. Gemini does better when the budget is short, which suggests that the RL agent has adapted its search to its training budget.

\paragraph{Search budget.} After RL, the agent makes about 27 tool calls per episode, against 16 after SFT, and runs 6.8 stability evaluations instead of 2.8 (Appendix~\ref{app:tools}). To see how much of its gain comes from this larger budget, we give the other models the same number of evaluations by sampling $k$ episodes per prompt and keeping the submission with the lowest $E_{\mathrm{hull}}$ under the reward MLIP (Figure~\ref{fig:discussion-budget}). At the same budget, SFT with this selection matches the RL agent at the metastable threshold and does better at $E_{\mathrm{hull}} \le 0$. RL thus teaches the agent to do in one episode what SFT needs several episodes and an external selection step for.

\begin{wraptable}{r}{0.37\linewidth}
\centering
\vspace{-12pt}
\caption{Plain RL against our reward (\%), both on Gemini 4 Argon data. Unconditional rows follow the protocol of Table~\ref{tab:uncond}.}
\label{tab:plain-rl}
\small
\begin{tabular}{@{}lcc@{}}
\toprule
& Plain RL & Ours \\
\midrule
\multicolumn{3}{@{}l}{Unconditional} \\
\quad Stable & \textbf{80.6} & 45.9 \\
\quad S.U.N. & 1.5 & \textbf{5.5} \\
\midrule
\multicolumn{3}{@{}l}{In-domain} \\
\quad Submission & 78.8 & \textbf{94.1} \\
\quad S.U.N. ($\le 0$) & 4.1 & \textbf{4.4} \\
\quad S.U.N. ($< 0.1$) & 22.9 & \textbf{25.9} \\
\midrule
\multicolumn{3}{@{}l}{Out-of-domain} \\
\quad Submission & 78.5 & \textbf{95.6} \\
\quad S.U.N. ($\le 0$) & \textbf{7.4} & 7.1 \\
\quad S.U.N. ($< 0.1$) & 19.4 & \textbf{25.0} \\
\bottomrule
\end{tabular}
\vspace{-10pt}
\end{wraptable}

\paragraph{Plain RL.} To measure what the group-based terms of our reward add, we repeat the RL stage on Gemini 4 Argon data with each episode scored on its own, without the diversity term, the shared credit, the history, or the tool's notice that a candidate repeats an earlier one (Table~\ref{tab:plain-rl}). On the unconditional task the plain agent is stable in 80.6\% of its samples, but its 8,057 stable structures reduce to only 158 distinct ones, so its S.U.N. rate is 1.5\% against 5.5\% with our reward. On the composition-conditioned tasks the difference is smaller. The two agents are similar at $E_{\mathrm{hull}} \le 0$, and at the metastable threshold the plain agent is lower by 3.0 points in-domain and 5.6 out-of-domain, as it submits less often and repeats structures more.

\paragraph{Reacting to tool feedback.} To see how the agent reacts to what its tools return, we look at every turn where it still has evaluations left and check whether it submits on the next turn, given the best $E_{\mathrm{hull}}$ it has found so far (Figure~\ref{fig:discussion-feedback}). After RL, the agent submits in 64\% of these turns when it holds a stable candidate and in only 20\% when all its candidates are unstable, a larger difference than after SFT (41\% against 12\%).

\paragraph{DFT validation.} All the results above rely on MLIPs, which are approximations. We therefore recomputed $E_{\mathrm{hull}}$ with DFT (Quantum ESPRESSO) for structures that our main SFT+RL agent submitted on the in-domain and out-of-domain tasks, leaving out those with f-electron elements, for which standard DFT is slow to converge and less reliable. Of the 24 structures that both held-out MLIPs call stable, 23 lie within 0.1~eV/atom of the hull in DFT, against only 2 of the 11 that only the reward MLIP calls stable. DFT thus supports our reported discoveries (Appendix~\ref{app:dft}).

\section{Conclusion}

We built an agent environment for crystal discovery, in which a language model uses computational tools over several turns, as a materials scientist would. We trained Qwen3.5-4B in this environment, first with SFT and then RL. After RL, the agent finds almost twice as many stable, unique, and novel structures, also for compositions it never saw in training, and performs about as well as Gemini 3.1 Pro, the model it learned from. A stronger teacher gives a stronger agent, although RL then adds less, and the agent remains behind that teacher. Its discoveries also hold up when checked with other MLIPs and with DFT. It offers a cheap way to search for candidates with a given composition or property, as in our search for lead-free perovskites. Without constraints, the agent often returns to the same structures, which keeps its S.U.N. rate below that of the best generative models, and making its search more diverse is an important next step. In the long term, we see this work as a step toward agents that take a plain description of the material a scientist needs and keep working until they find one that meets every requirement.

\subsection*{AI use statement}

In this work, we used generative AI tools to generate synthetic data sets (teacher model traces), implement methods, clean and reformat datasets, and interpret some of the results. We have not used generative AI tools to help develop conceptual frameworks, formulate claims, or provide the critical elements of our claims and hypotheses. 

Additionally, we used generative AI tools to create and edit software code, draft parts of this paper and edit it for readability, create and modify scientific figures, and identify and summarize existing literature. We have reviewed all AI-assisted work. The synthetic training data was generated by Gemini 3.1 Pro and Gemini 4 Argon in our own environment and filtered as described in Section~\ref{sec:training}; the AI-written code was reviewed by the authors and exercised in the experiments reported here; every claim we draw from the evaluations was checked by the authors against the raw evaluation outputs; AI-drafted text was revised by the authors prior to the submission; and the cited references were referenced and added manually. We take responsibility for the final content of this work, including text, claims or artifacts produced with the aid of generative AI.

\subsection*{Ethics statement}

The use of autonomous tools in science has enormous potential to accelerate discovery, for example of new materials for renewable energy, electronics, or carbon capture. However, making generative tools publicly available could also make it easier to design dangerous compounds, so researchers should address these problems and find ways to mitigate these risks. This work does not involve human subjects or personal data, and all data were used under their licenses and terms of use.

% (This section is \textbf{recommended} and does not count toward the page limit.)

% If authors feel that their paper submission raises questions regarding the Code
% of Ethics, they are encouraged to include a paragraph of Ethics Statement (at
% the end of the main text before references) to address potential concerns where
% appropriate. Topics include, but are not limited to, studies that involve human
% subjects, practices to data set releases, potentially harmful insights,
% methodologies and applications, potential conflicts of interest and sponsorship,
% discrimination/bias/fairness concerns, privacy and security issues, legal
% compliance, and research integrity issues (e.g., IRB, documentation, research
% ethics). This statement should not be more than 1 page.

\subsection*{Reproducibility statement}

We aim to make every part of our pipeline reproducible, from the environment to the evaluation. Section~\ref{sec:environment} describes the environment and its tools, and Section~\ref{sec:reward} and Appendix~\ref{app:reward} define the reward. Section~\ref{sec:training}, which also describes how the SFT data are collected and filtered, Section~\ref{sec:setting}, and Appendix~\ref{app:training} give the training recipe and hyperparameters, and Appendix~\ref{app:prompts} lists the prompts for each task. RL training of our main agent takes about 32 hours on 8 A100 GPUs. The evaluation protocol, including the MLIPs, relaxation settings, S.U.N. criteria, and number of episodes per task, is in Section~\ref{sec:setting}, standard errors are bootstrapped over prompts, and the DFT setup is in Appendix~\ref{app:dft}. We release the full pipeline, including the SFT data collection and filtering code, together with the curated SFT datasets, the trained models and the generated structures:

\begin{center}
\begin{tabular}{@{}c@{\hspace{0.6em}}l@{}}
\raisebox{-0.15em}{\Large\faGithub} & \textbf{Code:} \url{https://github.com/amayuelas/mat-rl} \\[0.5em]
\raisebox{-0.25em}{\includegraphics[height=1.25em]{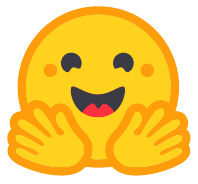}} & \textbf{Models and data:} \href{https://huggingface.co/collections/amayuelas/matrl}{\texttt{https://huggingface.co/collections/amayuelas/matrl}} \\
\end{tabular}
\end{center}

% (This section is \textbf{recommended} and does not count toward the page limit.)

% It is important that the work published in ICLR is reproducible. Authors are
% strongly encouraged to include a paragraph-long Reproducibility Statement at the
% end of the main text (before references) to discuss the efforts that have been
% made to ensure reproducibility. This paragraph should not itself describe
% details needed for reproducing the results, but rather reference the parts of
% the main paper, appendix, and supplemental materials that will help with
% reproducibility. For example, for novel models or algorithms, a link to an
% anonymous downloadable source code can be submitted as supplementary materials;
% for theoretical results, clear explanations of any assumptions and a complete
% proof of the claims can be included in the appendix; for any datasets used in
% the experiments, a complete description of the data processing steps can be
% provided in the supplementary materials. Each of the above are examples of
% things that can be referenced in the reproducibility statement.

% \subsubsection*{Author Contributions}
% If you'd like to, you may include  a section for author contributions as is done
% in many journals. This is optional and at the discretion of the authors.

\subsubsection*{Acknowledgments}
Alfonso Amayuelas and Stephen D. Wilson gratefully acknowledge support via the UC Santa Barbara NSF Quantum Foundry funded via the Q-AMASE-i program under award DMR-1906325.

This work used Delta GPU at the National Center for Supercomputing Applications through allocation MAT260062 from the Advanced Cyberinfrastructure Coordination Ecosystem: Services \& Support (ACCESS) program, which is supported by U.S. National Science Foundation grants \#2138259, \#2138286, \#2138307, \#2137603, and \#2138296.
% Use unnumbered third level headings for the acknowledgments. All
% acknowledgments, including those to funding agencies, go at the end of the paper.

\bibliography{references}
\bibliographystyle{iclr2027_conference}

\clearpage % appendices start on a new page
\appendix
% Float pages start at the top of the page, and long tables use a compact style
\makeatletter
\setlength{\@fptop}{0pt}
\setlength{\@fpsep}{14pt plus 4pt}
\makeatother
\newcommand{\compacttable}{\footnotesize\renewcommand{\arraystretch}{0.86}\setlength{\aboverulesep}{0.25ex}\setlength{\belowrulesep}{0.55ex}}
\section{Method Details}

\subsection{Reward Details}
\label{app:reward}

Table~\ref{tab:reward-terms} gives the value, range, and weight of each reward term described in Section~\ref{sec:reward}.

\begin{table}[!htbp]
\centering
\caption{Reward terms and weights. The property term is only active for property-conditioned tasks.}
\label{tab:reward-terms}
\small
\begin{tabular}{@{}lp{0.58\linewidth}cc@{}}
\toprule
Term & Value & Range & $\lambda_j$ \\
\midrule
$r_{\mathrm{val}}$ & 1 if the structure parses, is charge-balanced, and matches its space group; 0 otherwise & $\{0,1\}$ & 1 \\
$r_{\mathrm{nov}}$ & One minus the structural similarity to the closest Materials Project entry & $[0,1]$ & 0.5 \\
$r_{\mathrm{stab}}$ & $s(E_{\mathrm{hull}})$ (Eq.~\ref{eq:stability-score}) times the novelty factor; $\times 0$ if the constraint is violated, $\times 0.05$ for repeats in the group or history, $\times 0.3$ for compositions with a known stable structure & $[0,1]$ & 4 \\
$r_{\mathrm{prop}}$ & Band gap: 1 inside the requested range, linear to 0 at 1~eV outside it. & $[0,1]$ & 0.5 \\
$r_{\mathrm{disc}}$ & $1/k_i$ for a qualifying candidate (Eq.~\ref{eq:discovery-credit}); 0 for repeats in the history, $\times 0.3$ for compositions with a known stable structure & $[0,1]$ & 1 \\
$r_{\mathrm{div}}$ & 0.5 if no other candidate in the group matches the structure; 0 otherwise & $\{0,0.5\}$ & 1.5 \\
$r_{\mathrm{sub}}$ & $+1$ for an explicit submission, 0 if the best evaluated candidate is used instead, $-0.5$ if there is no valid candidate & $\{-0.5,0,1\}$ & 0.5 \\
\bottomrule
\end{tabular}
\end{table}

\paragraph{Stability score.} The stability term $r_{\mathrm{stab}}$ starts from a score of the candidate's energy above the hull $E$ (in eV/atom),
\begin{equation}
s(E) = \frac{1}{2}\exp\left(-\frac{E}{0.05}\right) + \frac{1}{2}\cdot\frac{1}{1 + E/0.3}.
\label{eq:stability-score}
\end{equation}
The first term peaks sharply at the hull, and the second decays slowly so that structures far from the hull still receive a signal ($s=0.44$ at 0.1~eV/atom and $0.19$ at 0.5~eV/atom). This score is multiplied by the novelty factor $\sigma\big((r_{\mathrm{nov}} - 0.55)/0.1\big)$, where $\sigma$ is the logistic function, which is close to 0 for a match to a known structure and close to 1 otherwise.

\FloatBarrier
\subsection{SFT Data Curation}
\label{app:sft-data}

\paragraph{Collection.} We draw 2,000 prompts from the MP-20 training split and run one episode of Gemini 3.1 Pro on each. Table~\ref{tab:sft-data} gives the number of prompts per task. The teacher works in the same environment as the agent, with at most 10 turns and 8 stability evaluations, and receives the same tool responses. The feedback in its episodes is therefore the feedback the agent sees during RL. No prompt comes from the MP-20 validation split or from WBM, which we use for evaluation.

\paragraph{Filtering.} We keep an episode only if the submitted structure is valid, receives a nonzero stability score, has a structural similarity below 0.5 to the closest Materials Project entry, and was submitted explicitly. For property-conditioned prompts, the structure must also fall inside the requested range. The property condition removes most episodes (566), followed by novelty (210), validity (32), stability (5), and missing submissions (4), which leaves 1,183 episodes.

\paragraph{Balancing.} Element-set prompts make up almost half of the kept episodes, and SFT only needs to teach the format and the tool loop before RL. We therefore cap element-set episodes at 500 and keep all the others. Within the capped task, we group episodes by their number of turns and number of distinct tools used, and sample evenly across the groups so that short and long searches are both represented. The final set has 1,123 episodes. A median episode has 10 turns, 17 tool calls, and 3 stability evaluations, and every episode fits in the 16,384-token context without truncation.

\paragraph{Gemini 4 Argon data.} We repeat the collection with Gemini 4 Argon on 2,000 training prompts with the same task mix, and apply the same filters and cap, which leaves 1,354 episodes. We remove 16 with malformed tool calls. These episodes are about twice as long as those of Gemini 3.1 Pro, so we raise the SFT context to 32,768 tokens and drop the 26 episodes that still do not fit. The final set has 1,312 episodes. Table~\ref{tab:sft-data} refers to the Gemini 3.1 Pro data.

\begin{table}[!htbp]
\centering
\caption{SFT episodes per task: collected from the teacher, kept after filtering, and used for training.}
\label{tab:sft-data}
\small
\begin{tabular}{@{}lccc@{}}
\toprule
Task & Collected & Filtered & Used \\
\midrule
Element set & 603 & 560 & 500 \\
Formula & 269 & 245 & 245 \\
Unconditional & 158 & 138 & 138 \\
Band gap & 499 & 212 & 212 \\
Bulk modulus & 471 & 28 & 28 \\
\midrule
Total & 2,000 & 1,183 & 1,123 \\
\bottomrule
\end{tabular}
\end{table}

\FloatBarrier
\subsection{Training Details}
\label{app:training}

This section gives the hyperparameters not listed in Section~\ref{sec:setting}.

\paragraph{Supervised fine-tuning.} We train for three epochs with a batch size of 8 and a learning rate of $2\times10^{-5}$.

\paragraph{Reinforcement learning.} Each step uses 8 prompts with $G=16$ episodes each, sampled at temperature 1.15 with at most 2,048 generated tokens per model response. The advantage is mean-centered and not normalized by the standard deviation. A token is dropped from the loss when its probability has moved by more than 0.2 from the policy that generated the episode, upwards for a positive advantage and downwards for a negative one. The penalty that keeps the model close to that policy is the squared log-ratio of the two probabilities, with weight $10^{-3}$. These are the \texttt{prime-rl} defaults, and they keep the updates stable when episodes come from a slightly older policy. All other loss settings follow the prime-rl defaults.

\paragraph{Training on Gemini 4 Argon data.} SFT uses the same recipe on the Gemini 4 Argon episodes (Appendix~\ref{app:sft-data}). RL runs for 300 steps instead of 200, with a context of 40,960 tokens and at most 4,096 generated tokens per response, because these episodes are longer. The reward changes in two ways. The discovery credit $r_{\mathrm{disc}}$ is halved for structures between 0 and 0.1~eV/atom above the hull, and the stability term takes the worse of the hull energies given by the reward MLIP and by Orb-v3 on the relaxed structure. Orb-v3 is therefore not held out for this model, and eSEN is. The stability tool that the agent calls is unchanged.

\FloatBarrier
\subsection{Task Prompts}
\label{app:prompts}

Each task fills a fixed template. The boxes below show one example prompt per task.

\begin{promptbox}{Element set}
Propose a thermodynamically stable inorganic crystal structure composed only of the elements: Li, Mn, O. Maximum 20 atoms per primitive cell.
\end{promptbox}

\begin{promptbox}{Formula}
Propose a thermodynamically stable inorganic crystal structure with the formula LiMnO2.
\end{promptbox}

\begin{promptbox}{Unconditional}
Propose a thermodynamically stable, novel inorganic crystal structure. Maximum 20 atoms per primitive cell.
\end{promptbox}

\begin{promptbox}{Band gap}
Propose a thermodynamically stable inorganic crystal structure with a moderate electronic band gap between 1.0 and 3.0 eV (PBE scale). Maximum 20 atoms per primitive cell.
\end{promptbox}

\FloatBarrier
\section{Composition-Conditioned Results}
\label{app:id-ood}

\subsection{Tool Usage}
\label{app:tools}

\begin{figure}[!htbp]
\centering
\includegraphics[scale=0.9]{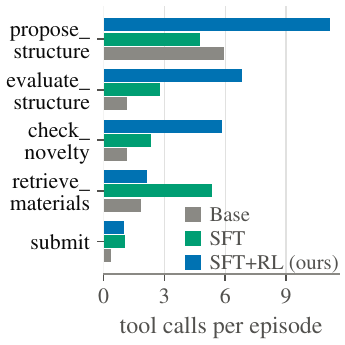}
\caption{Tool calls per episode, by tool and model, on the out-of-domain task.}
\label{fig:tool-usage}
\end{figure}

Figure~\ref{fig:tool-usage} shows how many times the base model and our main agent, after SFT and after RL, call each tool per episode on the out-of-domain task.

\FloatBarrier
\subsection{Additional Tables}

Table~\ref{tab:id-ood} gives the submission and S.U.N. rates plotted in Figure~\ref{fig:id-ood}. In all the tables, the SFT and SFT+RL rows of Qwen3.5-4B are grouped by the model that produced their SFT data, Gemini 3.1 Pro or Gemini 4 Argon.

\begin{table}[!htbp]
\centering
\caption{Submission and S.U.N. rates (\%) on composition-conditioned tasks, with in-domain (ID) compositions from MP-20 and out-of-domain (OOD) compositions from WBM. Subscripts are bootstrap standard errors over prompts.}
\label{tab:id-ood}
\compacttable
\begin{tabular}{@{}lcccccc@{}}
\toprule
& \multicolumn{2}{c}{Submission} & \multicolumn{2}{c}{S.U.N. ($\le 0$)} & \multicolumn{2}{c}{S.U.N. ($< 0.1$)} \\
\cmidrule(lr){2-3} \cmidrule(lr){4-5} \cmidrule(lr){6-7}
Model & ID & OOD & ID & OOD & ID & OOD \\
\midrule
GLM-5.3 Flash & \se{98.4}{0.6} & \se{99.5}{0.4} & \se{1.1}{0.3} & \se{2.0}{0.6} & \se{11.2}{1.2} & \se{10.2}{1.2} \\
Gemini 3.1 Pro & \se{99.2}{0.3} & \se{\textbf{99.8}}{0.2} & \se{4.1}{0.8} & \se{6.0}{1.0} & \se{21.2}{1.5} & \se{20.6}{1.6} \\
Gemini 4 Argon & \se{\textbf{99.4}}{0.3} & \se{99.0}{0.5} & \se{\textbf{8.5}}{1.5} & \se{\textbf{10.2}}{1.4} & \se{\textbf{37.5}}{2.3} & \se{\textbf{30.4}}{1.9} \\
\midrule
\multicolumn{7}{@{}l}{Qwen3.5-4B} \\
\quad Base & \se{32.6}{1.8} & \se{31.1}{1.7} & \se{0.0}{0.0} & \se{0.1}{0.1} & \se{1.6}{0.5} & \se{1.2}{0.4} \\
\midrule
\multicolumn{7}{@{}l}{Qwen3.5-4B, Gemini 3.1 Pro data} \\
\quad SFT & \se{94.0}{0.9} & \se{95.2}{0.7} & \se{2.0}{0.5} & \se{3.6}{0.7} & \se{11.4}{1.2} & \se{11.5}{1.4} \\
\quad SFT+RL & \se{\textbf{99.4}}{0.3} & \se{\textbf{99.8}}{0.2} & \se{2.8}{0.6} & \se{5.4}{1.1} & \se{20.5}{1.9} & \se{20.1}{2.0} \\
\midrule
\multicolumn{7}{@{}l}{Qwen3.5-4B, Gemini 4 Argon data} \\
\quad SFT & \se{89.8}{1.1} & \se{90.5}{1.2} & \se{4.1}{0.9} & \se{6.1}{1.3} & \se{23.5}{2.2} & \se{20.5}{2.1} \\
\quad SFT+RL & \se{94.1}{1.1} & \se{95.6}{0.8} & \se{4.4}{1.0} & \se{7.1}{1.3} & \se{25.9}{2.2} & \se{25.0}{2.3} \\
\bottomrule
\end{tabular}
\end{table}

Table~\ref{tab:id-ood-judges} reports S.U.N. rates for each MLIP separately, over 800 episodes per task. EquFlashV2 is the reward MLIP and is shown for reference only; the consensus counts a structure as stable only if both held-out MLIPs, Orb-v3 and eSEN, agree. Tables~\ref{tab:id-ood-funnel} and~\ref{tab:id-ood-funnel-ood} break these results down into counts, in-domain and out-of-domain. At $E_{\mathrm{hull}} \le 0$, each column keeps the structures from the previous one that are also unique, and then novel. Converged is the percentage of relaxations that reach $f_{\max}=0.02$~eV/\AA{} within 500 steps. In these tables, the best result for each MLIP is in bold. For the SFT+RL agent trained on Gemini 4 Argon data, Orb-v3 is part of the reward (Appendix~\ref{app:training}), so only its eSEN rows are held out.

\begin{table}[!htbp]
\centering
\caption{S.U.N. rates (\%) per MLIP on in-domain (ID) and out-of-domain (OOD) composition-conditioned tasks.}
\label{tab:id-ood-judges}
\compacttable
\begin{tabular}{@{}llcccc@{}}
\toprule
& & \multicolumn{2}{c}{S.U.N. ($\le 0$)} & \multicolumn{2}{c}{S.U.N. ($< 0.1$)} \\
\cmidrule(lr){3-4} \cmidrule(lr){5-6}
Model & MLIP & ID & OOD & ID & OOD \\
\midrule
\multirow{4}{*}{GLM-5.3 Flash} & EquFlashV2 (reward) & 2.2 & 2.2 & 12.5 & 11.5 \\
 & Orb-v3 & 2.0 & 3.2 & 16.5 & 16.4 \\
 & eSEN & 1.8 & 3.1 & 14.2 & 13.0 \\
\cmidrule(l){2-6}
 & Consensus & 1.1 & 2.0 & 11.2 & 10.2 \\
\midrule
\multirow{4}{*}{Gemini 3.1 Pro} & EquFlashV2 (reward) & 3.9 & 6.4 & 22.2 & 22.1 \\
 & Orb-v3 & 4.8 & 6.9 & 25.6 & 22.4 \\
 & eSEN & 4.8 & 7.0 & 23.5 & 22.9 \\
\cmidrule(l){2-6}
 & Consensus & 4.1 & 6.0 & 21.2 & 20.6 \\
\midrule
\multirow{4}{*}{Gemini 4 Argon} & EquFlashV2 (reward) & \textbf{8.8} & \textbf{11.2} & \textbf{38.1} & \textbf{31.1} \\
 & Orb-v3 & \textbf{9.6} & \textbf{11.4} & \textbf{39.8} & \textbf{31.4} \\
 & eSEN & \textbf{9.1} & \textbf{11.5} & \textbf{38.6} & \textbf{31.4} \\
\cmidrule(l){2-6}
 & Consensus & \textbf{8.5} & \textbf{10.2} & \textbf{37.5} & \textbf{30.4} \\
\midrule
\multicolumn{6}{@{}l}{Qwen3.5-4B} \\
\multirow{4}{*}{\quad Base} & EquFlashV2 (reward) & 0.4 & 0.8 & 1.6 & 2.4 \\
 & Orb-v3 & 0.8 & 0.4 & 4.2 & 3.1 \\
 & eSEN & 0.6 & 0.2 & 2.9 & 1.9 \\
\cmidrule(l){2-6}
 & Consensus & 0.0 & 0.1 & 1.6 & 1.2 \\
\cmidrule(l){1-6}
\multicolumn{6}{@{}l}{Qwen3.5-4B, Gemini 3.1 Pro data} \\
\multirow{4}{*}{\quad SFT} & EquFlashV2 (reward) & 3.4 & 3.9 & 14.6 & 13.4 \\
 & Orb-v3 & 3.0 & 4.1 & 18.2 & 16.6 \\
 & eSEN & 3.0 & 4.2 & 15.4 & 14.2 \\
\cmidrule(l){2-6}
 & Consensus & 2.0 & 3.6 & 11.4 & 11.5 \\
\cmidrule(l){1-6}
\multirow{4}{*}{\quad SFT+RL} & EquFlashV2 (reward) & 4.4 & 6.0 & 21.8 & 20.4 \\
 & Orb-v3 & 3.5 & 6.5 & 25.8 & 23.5 \\
 & eSEN & 3.9 & 6.9 & 24.4 & 23.0 \\
\cmidrule(l){2-6}
 & Consensus & 2.8 & 5.4 & 20.5 & 20.1 \\
\midrule
\multicolumn{6}{@{}l}{Qwen3.5-4B, Gemini 4 Argon data} \\
\multirow{4}{*}{\quad SFT} & EquFlashV2 (reward) & 5.2 & 6.5 & 24.5 & 21.5 \\
 & Orb-v3 & 4.8 & 7.2 & 28.8 & 24.4 \\
 & eSEN & 4.9 & 7.1 & 27.1 & 23.9 \\
\cmidrule(l){2-6}
 & Consensus & 4.1 & 6.1 & 23.5 & 20.5 \\
\cmidrule(l){1-6}
\multirow{4}{*}{\quad SFT+RL} & EquFlashV2 (reward) & 4.2 & 6.8 & 26.4 & 25.2 \\
 & Orb-v3 & 5.4 & 7.9 & 30.8 & 28.5 \\
 & eSEN & 5.1 & 8.1 & 29.5 & 27.9 \\
\cmidrule(l){2-6}
 & Consensus & 4.4 & 7.1 & 25.9 & 25.0 \\
\bottomrule
\end{tabular}
\end{table}

\begin{table}[!htbp]
\centering
\caption{Breakdown of discoveries per MLIP on the in-domain composition-conditioned task (counts out of 800 episodes).}
\label{tab:id-ood-funnel}
\compacttable\renewcommand{\arraystretch}{0.83}\setlength{\aboverulesep}{0.2ex}\setlength{\belowrulesep}{0.4ex} % fits both on one page
\begin{tabular}{@{}llcccccc@{}}
\toprule
& & \multicolumn{3}{c}{$E_{\mathrm{hull}} \le 0$} & \multicolumn{2}{c}{$E_{\mathrm{hull}} < 0.1$} & \\
\cmidrule(lr){3-5} \cmidrule(lr){6-7}
Model & MLIP & Stable & Unique & Novel & Stable & S.U.N. & Converged \\
\midrule
\multirow{3}{*}{GLM-5.3 Flash} & EquFlashV2 (reward) & 28 & 20 & 18 & 198 & 100 & 97 \\
 & Orb-v3 & 27 & 20 & 16 & 252 & 132 & 98 \\
 & eSEN & 29 & 21 & 14 & 244 & 114 & 77 \\
\cmidrule(l){1-8}
\multirow{3}{*}{Gemini 3.1 Pro} & EquFlashV2 (reward) & 81 & 34 & 31 & 446 & 178 & 100 \\
 & Orb-v3 & 97 & 41 & 38 & 492 & 205 & 100 \\
 & eSEN & 103 & 42 & 38 & 487 & 188 & 91 \\
\cmidrule(l){1-8}
\multirow{3}{*}{Gemini 4 Argon} & EquFlashV2 (reward) & \textbf{209} & \textbf{76} & \textbf{70} & \textbf{679} & \textbf{305} & 100 \\
 & Orb-v3 & \textbf{215} & \textbf{83} & \textbf{77} & \textbf{691} & \textbf{318} & 100 \\
 & eSEN & \textbf{208} & \textbf{77} & \textbf{73} & \textbf{689} & \textbf{309} & 96 \\
\cmidrule(l){1-8}
\multicolumn{8}{@{}l}{Qwen3.5-4B} \\
\multirow{3}{*}{\quad Base} & EquFlashV2 (reward) & 5 & 3 & 3 & 18 & 13 & 97 \\
 & Orb-v3 & 9 & 7 & 6 & 40 & 34 & 98 \\
 & eSEN & 13 & 8 & 5 & 39 & 23 & 67 \\
\cmidrule(l){1-8}
\multicolumn{8}{@{}l}{Qwen3.5-4B, Gemini 3.1 Pro data} \\
\multirow{3}{*}{\quad SFT} & EquFlashV2 (reward) & 42 & 29 & 27 & 186 & 117 & 97 \\
 & Orb-v3 & 40 & 27 & 24 & 237 & 146 & 98 \\
 & eSEN & 45 & 29 & 24 & 220 & 123 & 75 \\
\cmidrule(l){1-8}
\multirow{3}{*}{\quad SFT+RL} & EquFlashV2 (reward) & 65 & 38 & 35 & 278 & 174 & 98 \\
 & Orb-v3 & 55 & 30 & 28 & 337 & 206 & 99 \\
 & eSEN & 67 & 34 & 31 & 333 & 195 & 81 \\
\cmidrule(l){1-8}
\multicolumn{8}{@{}l}{Qwen3.5-4B, Gemini 4 Argon data} \\
\multirow{3}{*}{\quad SFT} & EquFlashV2 (reward) & 62 & 47 & 42 & 294 & 196 & 98 \\
 & Orb-v3 & 63 & 45 & 38 & 344 & 230 & 97 \\
 & eSEN & 64 & 46 & 39 & 337 & 217 & 77 \\
\cmidrule(l){1-8}
\multirow{3}{*}{\quad SFT+RL} & EquFlashV2 (reward) & 64 & 39 & 34 & 320 & 211 & 99 \\
 & Orb-v3 & 72 & 47 & 43 & 363 & 246 & 99 \\
 & eSEN & 86 & 47 & 41 & 372 & 236 & 90 \\
\bottomrule
\end{tabular}
\end{table}

\begin{table}[!htbp]
\centering
\caption{Breakdown of discoveries per MLIP on the out-of-domain composition-conditioned task (counts out of 800 episodes).}
\label{tab:id-ood-funnel-ood}
\compacttable\renewcommand{\arraystretch}{0.83}\setlength{\aboverulesep}{0.2ex}\setlength{\belowrulesep}{0.4ex} % fits both on one page
\begin{tabular}{@{}llcccccc@{}}
\toprule
& & \multicolumn{3}{c}{$E_{\mathrm{hull}} \le 0$} & \multicolumn{2}{c}{$E_{\mathrm{hull}} < 0.1$} & \\
\cmidrule(lr){3-5} \cmidrule(lr){6-7}
Model & MLIP & Stable & Unique & Novel & Stable & S.U.N. & Converged \\
\midrule
\multirow{3}{*}{GLM-5.3 Flash} & EquFlashV2 (reward) & 27 & 20 & 18 & 157 & 92 & 99 \\
 & Orb-v3 & 37 & 28 & 26 & 200 & 131 & 99 \\
 & eSEN & 35 & 26 & 25 & 194 & 104 & 86 \\
\cmidrule(l){1-8}
\multirow{3}{*}{Gemini 3.1 Pro} & EquFlashV2 (reward) & 133 & 55 & 51 & 419 & 177 & 100 \\
 & Orb-v3 & 148 & 58 & 55 & 427 & 179 & 100 \\
 & eSEN & 146 & 58 & 56 & 436 & 183 & 97 \\
\cmidrule(l){1-8}
\multirow{3}{*}{Gemini 4 Argon} & EquFlashV2 (reward) & \textbf{282} & \textbf{92} & \textbf{90} & \textbf{626} & \textbf{249} & 100 \\
 & Orb-v3 & \textbf{286} & \textbf{91} & \textbf{91} & \textbf{624} & \textbf{251} & 100 \\
 & eSEN & \textbf{286} & \textbf{93} & \textbf{92} & \textbf{635} & \textbf{251} & 99 \\
\cmidrule(l){1-8}
\multicolumn{8}{@{}l}{Qwen3.5-4B} \\
\multirow{3}{*}{\quad Base} & EquFlashV2 (reward) & 6 & 6 & 6 & 23 & 19 & 97 \\
 & Orb-v3 & 3 & 3 & 3 & 32 & 25 & 97 \\
 & eSEN & 3 & 3 & 2 & 26 & 15 & 65 \\
\cmidrule(l){1-8}
\multicolumn{8}{@{}l}{Qwen3.5-4B, Gemini 3.1 Pro data} \\
\multirow{3}{*}{\quad SFT} & EquFlashV2 (reward) & 60 & 34 & 31 & 163 & 107 & 99 \\
 & Orb-v3 & 64 & 35 & 33 & 199 & 133 & 99 \\
 & eSEN & 61 & 34 & 34 & 187 & 114 & 81 \\
\cmidrule(l){1-8}
\multirow{3}{*}{\quad SFT+RL} & EquFlashV2 (reward) & 76 & 49 & 48 & 259 & 163 & 99 \\
 & Orb-v3 & 89 & 53 & 52 & 290 & 188 & 99 \\
 & eSEN & 91 & 56 & 55 & 296 & 184 & 88 \\
\cmidrule(l){1-8}
\multicolumn{8}{@{}l}{Qwen3.5-4B, Gemini 4 Argon data} \\
\multirow{3}{*}{\quad SFT} & EquFlashV2 (reward) & 91 & 59 & 52 & 250 & 172 & 99 \\
 & Orb-v3 & 102 & 63 & 58 & 282 & 195 & 99 \\
 & eSEN & 96 & 60 & 57 & 289 & 191 & 85 \\
\cmidrule(l){1-8}
\multirow{3}{*}{\quad SFT+RL} & EquFlashV2 (reward) & 100 & 59 & 54 & 295 & 202 & 100 \\
 & Orb-v3 & 108 & 68 & 63 & 323 & 228 & 100 \\
 & eSEN & 108 & 68 & 65 & 330 & 223 & 92 \\
\bottomrule
\end{tabular}
\end{table}

\FloatBarrier
\subsection{Example Trajectory}
\label{app:trajectory}

\begin{figure}[!htbp]
    \centering
    % the right margin of the image is empty, so it is cropped
    \includegraphics[height=6.75in,trim=0 0 108 0,clip]{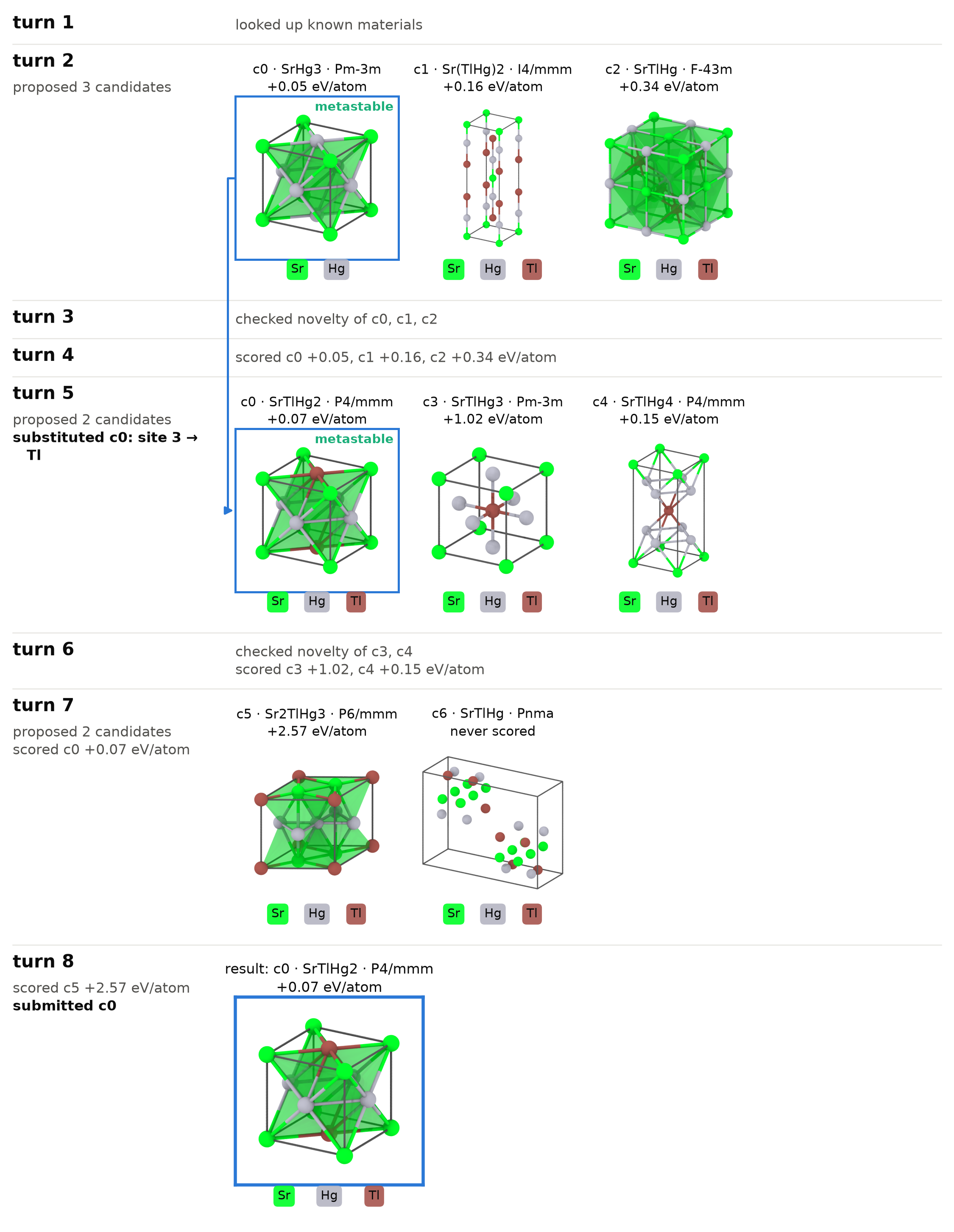}
    \caption{Multi-turn trajectory of the Qwen3.5-4B SFT+RL agent on an in-domain prompt with target composition SrTlHg$_2$. Each row is one turn, labelled with the tool calls made in that turn; the crystals in a row are the candidates created there, annotated with the energy above hull returned by the in-episode MLIP. The submitted structure is shown again as the result in the turn in which it was submitted. Blue frames and arrows mark the submitted candidate: proposed as SrHg$_3$ (Pm-3m) at turn 2, edited by substituting site 3 to Tl at turn 5, re-scored at turn 7 and submitted at turn 8. Renders: OVITO, with cation coordination polyhedra.}
    \label{fig:trajectory}
\end{figure}

Figure~\ref{fig:trajectory} shows one complete episode of our main SFT+RL agent on an in-domain composition-conditioned prompt.

\FloatBarrier
\section{DFT Validation}
\label{app:dft}

Table~\ref{tab:dft} lists the structures from our main SFT+RL agent that we checked with DFT, from the in-domain and out-of-domain tasks and without f-electron elements. We relax each structure with Quantum ESPRESSO and compute its energy above the hull from its DFT energy, the DFT energies of the elements, and the Materials Project hull. Since this overestimates $E_{\mathrm{hull}}$ for halides and sulfides, for CdI$_2$ and CrAgS$_2$ we also compute the competing phases with DFT. On 16 known materials, 9 on the hull and 7 above it, this setup classifies all of them correctly. Of the 24 structures that both held-out MLIPs call stable, 23 lie within 0.1~eV/atom of the hull, while only 2 of the 11 that only the reward MLIP calls stable do.

\begin{table}[!htbp]
\centering
\caption{DFT check of structures from our main SFT+RL agent. MLIP columns give $E_{\mathrm{hull}}$ (eV/atom) after relaxation, with the held-out value being the larger of Orb-v3 and eSEN. $\le$ marks an upper bound from a relaxation that did not finish, and failed means that DFT did not converge. $^\dagger$Oxide, for which our faster DFT setup overestimates $E_{\mathrm{hull}}$. $^\ddagger$From a self-consistent calculation that also computes the competing phases with DFT.}
\label{tab:dft}
\small
\begin{tabular}{@{}llcccl@{}}
\toprule
Task & Formula & Reward MLIP & Held-out MLIP & DFT & Verdict \\
\midrule
\multicolumn{6}{@{}l}{\emph{Stable under both held-out MLIPs} (23 of 24 within 0.1~eV/atom)} \\
ID & CdI$_{2}$ & $-0.022$ & $-0.018$ & $\le 0$$^\ddagger$ & within 0.1 \\
ID & CrAgS$_{2}$ & $-0.004$ & $-0.004$ & $\le 0$$^\ddagger$ & within 0.1 \\
ID & Rb$_{3}$AgF$_{6}$ & $-0.043$ & $-0.047$ & $\le 0.256$ & not finished \\
ID & ScIr$_{2}$ & $-0.026$ & $-0.019$ & $\le -0.021$ & within 0.1 \\
ID & SrTlHg & $0.001$ & $-0.000$ & $\le 0$ & within 0.1 \\
ID & TaGeIr & $0.076$ & $-0.083$ & $\le 0$ & within 0.1 \\
ID & Ti$_{2}$Ru & $-0.013$ & $-0.009$ & $\le 0$ & within 0.1 \\
ID & ZrNiPb & $-0.064$ & $-0.071$ & $\le 0$ & within 0.1 \\
OOD & Ba(SnRh)$_{2}$ & $-0.095$ & $-0.092$ & $\le -0.108$ & within 0.1 \\
OOD & BaSnRh & $-0.082$ & $-0.089$ & $\le -0.103$ & within 0.1 \\
OOD & CaWN$_{2}$ & $-0.282$ & $-0.285$ & $\le 0$ & within 0.1 \\
OOD & CaWN$_{2}$ & $-0.099$ & $-0.103$ & $0.012$ & within 0.1 \\
OOD & CaWN$_{2}$ & $-0.091$ & $-0.091$ & $0.037$ & within 0.1 \\
OOD & CsInBi & $-0.015$ & $-0.013$ & $\le 0$ & within 0.1 \\
OOD & NbVGe & $-0.034$ & $-0.032$ & $\le 0$ & within 0.1 \\
OOD & Sc$_{2}$Al$_{3}$Ir & $-0.076$ & $-0.072$ & $\le 0$ & within 0.1 \\
OOD & ScAlIr & $-0.008$ & $-0.016$ & $\le 0$ & within 0.1 \\
OOD & ScIr$_{2}$ & $-0.026$ & $-0.019$ & $\le 0$ & within 0.1 \\
OOD & Sr(SiNi)$_{2}$ & $-0.040$ & $-0.036$ & $\le 0$ & within 0.1 \\
OOD & Y(PIr)$_{2}$ & $-0.064$ & $-0.048$ & $\le 0$ & within 0.1 \\
OOD & YPIr & $-0.017$ & $-0.026$ & $\le 0$ & within 0.1 \\
OOD & YPIr & $0.003$ & $-0.002$ & $\le 0$ & within 0.1 \\
OOD & ZrAsRh & $-0.064$ & $-0.098$ & $\le 0$ & within 0.1 \\
OOD & ZrSbIr & $-0.145$ & $-0.200$ & $\le 0$ & within 0.1 \\
\midrule
\multicolumn{6}{@{}l}{\emph{Stable under the reward MLIP only} (2 of 11 within 0.1~eV/atom)} \\
ID & CaMn(Ir$_{4}$O$_{5}$)$_{2}$ & $-526$ & $14$ & -- & failed \\
ID & Li$_{2}$GaPd$_{2}$ & $-11$ & $0.991$ & -- & failed \\
ID & Li$_{2}$GaPd$_{3}$ & $-8.600$ & $12$ & $0.385$ & above \\
ID & Li$_{2}$TiZnO$_{4}$ & $-0.164$ & $1.636$ & -- & failed \\
ID & Li$_{2}$TiZnO$_{5}$ & $-4.205$ & $0.406$ & -- & failed \\
ID & Li$_{6}$Ga$_{6}$Pd & $-329$ & $13$ & -- & failed \\
ID & LiSb$_{2}$O$_{7}$ & $-0.305$ & $0.812$ & $1.453$ & above$^\dagger$ \\
ID & LiTiO$_{3}$ & $-3.576$ & $11$ & $0.938$ & above$^\dagger$ \\
ID & LiZn$_{2}$ & $-0.003$ & $0.003$ & $\le 0$ & within 0.1 \\
OOD & ScGeIr & $-0.001$ & $0.008$ & $0.011$ & within 0.1 \\
OOD & Ti$_{2}$Rh$_{2}$Se & $-700$ & $14$ & -- & failed \\
\bottomrule
\end{tabular}
\end{table}

\FloatBarrier
\section{Lead-free Perovskites}
\label{app:perovskite}

\paragraph{Setup.} We use three lead compounds as references, CsPbI$_3$ (1.50~eV), CsPbBr$_3$ (2.16~eV), and CsPbCl$_3$ (2.28~eV). We predict their band gaps from their Materials Project structures with the same model the agent uses as a tool, so any systematic error of the model affects the target and the candidates in the same way. An episode counts as a success if the submitted structure contains no lead, has ABX$_3$ stoichiometry, has a band gap within 0.2~eV of the reference, is stable ($E_{\mathrm{hull}} < 0.1$~eV/atom under the reward MLIP), and is novel (similarity below 0.9 to the closest known structure). We run our main Qwen3.5-4B SFT+RL agent for 512 episodes per reference, with 10 turns and 6 stability evaluations per episode.

\begin{figure}[!htbp]
\centering
\includegraphics[width=0.6\linewidth]{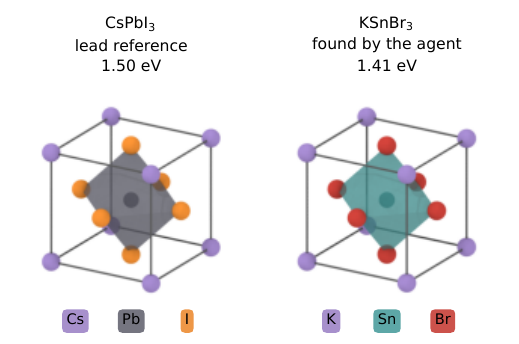}
\caption{CsPbI$_3$ and KSnBr$_3$, one of the materials found by the agent, have the same cubic perovskite structure, with the metal (Pb or Sn) at the center of an octahedron of halide atoms. Band gaps are predicted by the band-gap model.}
\label{fig:perovskite-structures}
\end{figure}

\begin{figure}[!htbp]
\centering
\includegraphics{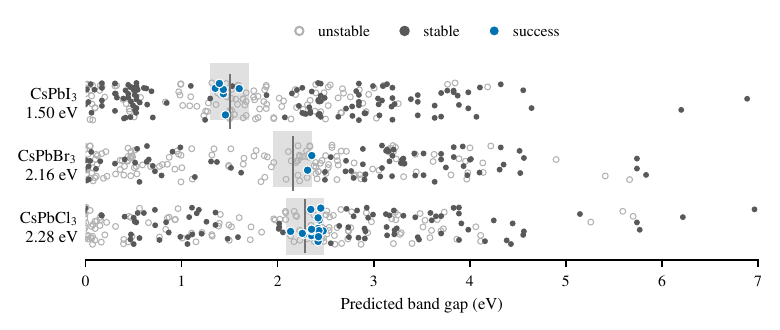}
\caption{Predicted band gaps of the lead-free ABX$_3$ submissions, one row per lead compound, with its band gap (line) and the $\pm 0.2$~eV target (shaded). Each dot is one episode, colored as unstable ($E_{\mathrm{hull}} \ge 0.1$~eV/atom), stable, or a full success (stable, novel, and in the target). Only the 798 episodes where the agent predicted the band gap of its submission are shown.}
\label{fig:perovskite-gaps}
\end{figure}

\paragraph{Results.} Out of 1,536 episodes, 99.7\% end with a submitted structure, 98.6\% with one that contains no lead, and 87.8\% with one that is also ABX$_3$. About 30\% are also stable and novel, but only 24 (1.6\%) also have the right band gap, so the band gap is by far the hardest condition. The success rate stays about the same as we run more episodes, but the agent keeps finding new materials, with 2 distinct ones after 128 episodes per reference, 7 after 256, and 8 after 512. Table~\ref{tab:perovskite} lists them, Figure~\ref{fig:perovskite-gaps} shows how the band gaps of all lead-free submissions spread around the targets, and Figure~\ref{fig:perovskite-structures} compares one of them with its lead reference. For the tolerance and octahedral factors in Figure~\ref{fig:perovskite} we use Shannon radii, with 12-fold coordination for the A site and 6-fold for the B site and the halide. Sn$^{2+}$ has no Shannon radius, so we use 1.10~\AA{}. With 1.18~\AA{} instead, RbSnI$_3$ stays in the perovskite region and KSnBr$_3$ moves to its edge ($t = 0.81$). All of them are cubic perovskites ($Pm\bar{3}m$). Only KGeI$_3$ and RbMgI$_3$ are new compositions, and a self-consistent DFT calculation places both within 0.1~eV/atom of the hull (0.080 and 0.075~eV/atom). The other five are already in Materials Project with lower-energy structures that are not cubic, so for these the agent found new cubic polymorphs rather than new compounds. TlCdCl$_3$ contains no lead, but it contains thallium, which is also toxic. Figure~\ref{fig:perovskite-episode} shows one of the episodes that found KSnBr$_3$. The agent proposes several Sn and Ge variants at once, drops the three that the novelty check reports as known, checks the band gap of the one left, and tries a few backups before submitting it.

\begin{table}[!htbp]
\centering
\caption{Lead-free perovskites found by the agent. Band gap and $E_{\mathrm{hull}}$ are medians over the successful episodes, and all structures are cubic ($Pm\bar{3}m$). The last column gives the lowest-energy Materials Project phase of the same composition, if any.}
\label{tab:perovskite}
\small
\begin{tabular}{@{}llcccl@{}}
\toprule
Reference & Material & Episodes & Band gap (eV) & $E_{\mathrm{hull}}$ (eV/atom) & MP phase \\
\midrule
CsPbI$_3$ (1.50~eV) & KSnBr$_3$ & 4 & 1.41 & 0.071 & $Pnma$ \\
 & KGeI$_3$ & 2 & 1.44 & 0.092 & -- \\
 & RbSnI$_3$ & 1 & 1.60 & 0.077 & $Pnma$ \\
\midrule
CsPbBr$_3$ (2.16~eV) & CsMgI$_3$ & 2 & 2.33 & 0.076 & $P6_3/mmc$ \\
\midrule
CsPbCl$_3$ (2.28~eV) & CsMgI$_3$ & 8 & 2.39 & 0.066 & $P6_3/mmc$ \\
 & RbMgI$_3$ & 3 & 2.26 & 0.073 & -- \\
 & CsBaI$_3$ & 3 & 2.43 & 0.074 & $Pnma$ \\
 & TlCdCl$_3$ & 1 & 2.47 & 0.053 & $Pnma$ \\
\bottomrule
\end{tabular}
\end{table}

\begin{figure}[!htbp]
\begin{promptbox}{Episode for CsPbI$_3$ (target 1.50 eV)}
1 retrieve\_materials: Rb-Sn-I, Rb-Sn-Br, Cs-Ge-I, Cs-Sn-Br\\
2 propose\_structure (Pm-3m): CsSnCl3, RbSnCl3, RbGeI3, KSnBr3\\
3 check\_novelty: only KSnBr3 is novel\\
4 evaluate\_structure(KSnBr3): E\_hull = 0.067 eV/atom\\
\phantom{4 }predict\_band\_gap(KSnBr3): 1.42 eV\\
\phantom{4 }propose\_structure: CsCaI3, KCaI3, RbCaI3, CsSrI3 (backups)\\
5--6 screen backups: known, E\_hull 0.12--0.20 eV/atom, or gap 3.06 eV\\
7 submit(KSnBr3)
\end{promptbox}
\caption{One successful episode for the CsPbI$_3$ target, with one line per turn and shortened tool outputs.}
\label{fig:perovskite-episode}
\end{figure}

\FloatBarrier
\end{document}

%% file: math_commands.tex
\usepackage{amsmath,amsfonts,bm}

\def\eqref#1{equation~\ref{#1}}
\def\1{\bm{1}}

\DeclareMathAlphabet{\mathsfit}{\encodingdefault}{\sfdefault}{m}{sl}
\SetMathAlphabet{\mathsfit}{bold}{\encodingdefault}{\sfdefault}{bx}{n}